\documentclass[10pt,letterpaper]{article}
\usepackage{viscode-preprint}
\newcommand{\method}{VisCode}
\newcommand{\paperTitle}{Look Before You Code: Visual Priors for Agentic Image Generation}
\title{Look Before You Code:\\[3pt]Visual Priors for Agentic Image Generation}
\newcommand{\authorMetadata}{Jiahang Li, Jiang Lin, Weitao Chen, Duo Li, Zili Yi}
\author{Jiahang Li\qquad Jiang Lin\qquad Weitao Chen\qquad Duo Li\qquad Zili Yi\textsuperscript{*}}
\newcommand{\institution}{Nanjing University}
\newcommand{\firstemail}{652026710011@smail.nju.edu.cn}
\newcommand{\bylinenote}{%
  First author: Jiahang Li \textless\href{mailto:\firstemail}{\firstemail}\textgreater.
  \quad\textsuperscript{*}Corresponding author: Zili Yi.}
\date{}

\hypersetup{pdftitle={\paperTitle},pdfauthor={\authorMetadata}}
\begin{document}
\maketitle
\begin{abstract}
Code-driven image generation seeks to combine programmatic
control with generative visual richness.
However, text-only programs can impose simplistic layouts,
while image-based rendering can inherit schematic appearance
or alter the intended structure.
We present VisCode, a framework that brings generative
visual priors into SVG planning and explicitly guides
synthesis without task-specific training.
A code agent constructs and revises an executable SVG
from a generated draft under the original request.
A single reference pass extracts query features for
injection during denoising, guiding structure while
allowing appearance to develop beyond the sketch.
VisCode improves GenEval++ accuracy over direct generation
by 18.21 and 3.93 percentage points with FLUX and
Qwen-Image, respectively.
Under shared SVG references on GenEval, it outperforms
the evaluated structural-control baselines, reaching
74.55\% and 91.83\% accuracy with the two backbones.
The benefits extend beyond compositional correctness:
in VLM-judged visual realism, VisCode with Qwen-Image
receives more preferences than GPT-Image-1.5 with
text-only SVG planning, winning 55.7\% of paired
comparisons and losing 27.5\%.
Together, these results support the complementary
value of visually grounded planning and explicit
structural guidance.
\end{abstract}
\par\vspace{12pt}\noindent\begin{minipage}{\linewidth}
\centering
\includegraphics[width=.54\linewidth]{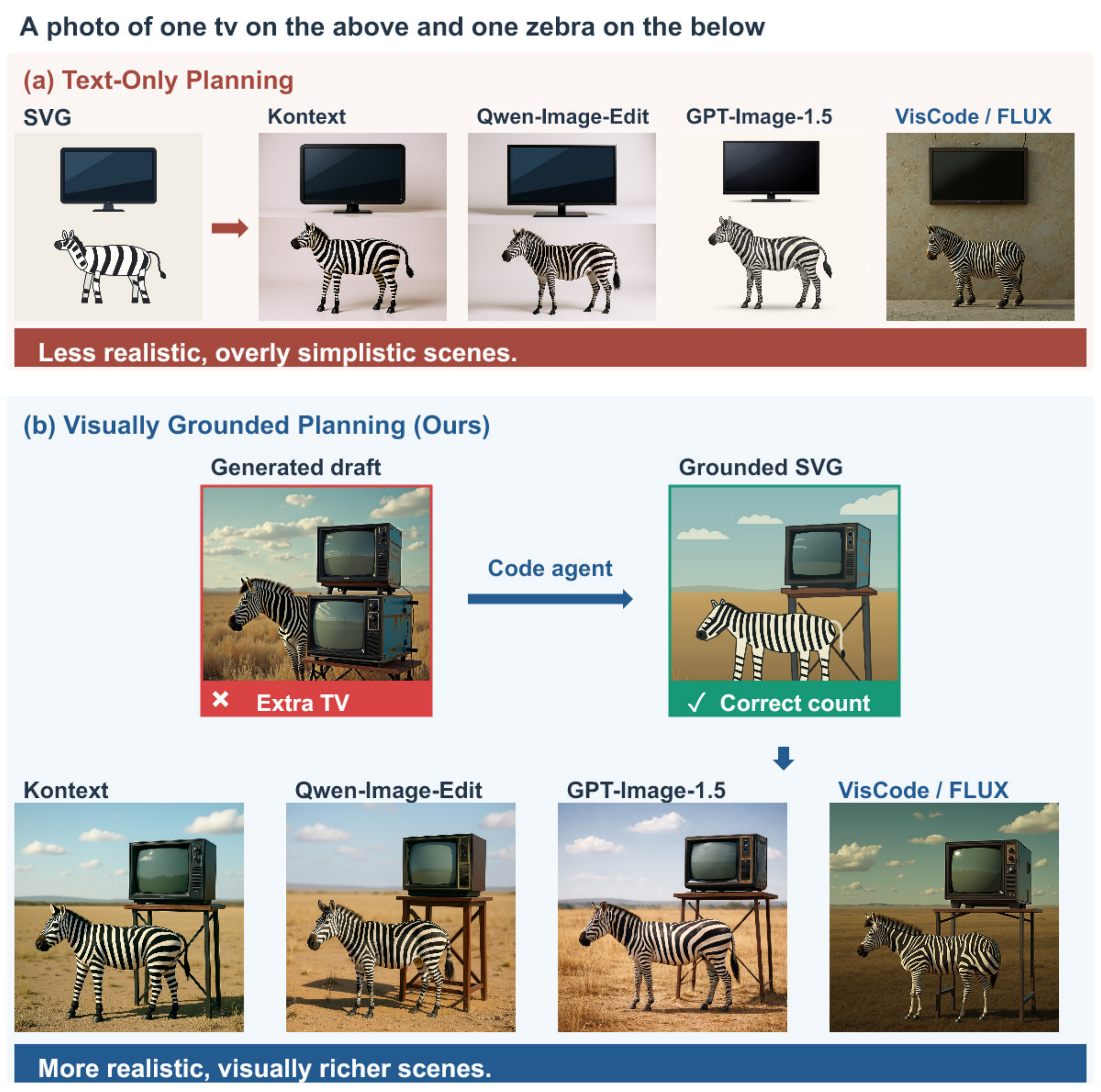}
\captionof{figure}{\textbf{A correct composition need not be a convincing
scene.} Text-only SVG planning can satisfy compositional
constraints while producing isolated arrangements that
persist through rendering.
Visually grounded SVG planning provides richer scene
organization, enabling downstream generators to produce
more realistic and visually compelling images.}
\label{fig:teaser}
\end{minipage}\finishfirstpage

\section{Introduction}

Recent methods such as GenClaw and CoCo use executable programs
to turn textual requests into explicit visual plans~\cite{genclaw,coco}.
By specifying objects, counts, positions, and drawing order in code,
agents can inspect and revise a composition before image
synthesis~\cite{vpgen}. GenClaw follows an appealing division of labor:
the code agent constructs a sketch, and an image generator supplies
textures, materials, and lighting. The goal is to combine programmatic
controllability with generative visual richness. However, existing pipelines do not fully realize this
complementarity: text-only sketches constrain the generator
with impoverished scene layouts, while image-based rendering
leaves structural fidelity to the model's implicit
interpretation of the reference.
Realizing this division of labor requires both a useful visual plan
and a reliable way to convey it to generation.

An explicit arrangement is not necessarily a useful scene plan.
Text-only SVG construction can satisfy the request through isolated
or physically unsupported configurations, committing the generator
to incidental choices about viewpoint, spacing, and context.
Figure~\ref{fig:teaser} illustrates this problem with a television above
a zebra. Stacking two isolated objects satisfies the relation but
leaves the television's support and surrounding environment unresolved.
Across the illustrated renderers, this arrangement persists; even
GPT-Image-1.5 improves texture while retaining the unsupported layout.
The program intended to guide generation can thus become a bottleneck
for visual quality, restricting the generator's own scene-layout priors.

\begin{table}[!htbp]
\centering
\footnotesize
\setlength{\tabcolsep}{6pt}
\caption{\textbf{Comparison of pipeline configurations.}
Visual draft denotes a generated image used as a planning
reference or directly for query extraction.
Scene rules denote explicit instructions for object
interaction, contact, and physically plausible support
during SVG planning.}
\label{tab:design}
\resizebox{.97\linewidth}{!}{%
\begin{tabular}{lcccc}
\toprule
Configuration & Visual draft & SVG planning
& Scene rules & Explicit injection \\
\midrule
Direct generation
& \designno & \designno & \designno & \designno \\
GenClaw (SVG)~\cite{genclaw}
& \designno & \designyes & \designno & \designno \\
Text-only SVG
& \designno & \designyes & \designno & \designyes \\
Draft injection
& \designyes & \designno & \designno & \designyes \\
\textbf{VisCode}
& \designyes & \designyes & \designyes & \designyes \\
\bottomrule
\end{tabular}}
\end{table}

A second difficulty lies in the transfer from program to image.
GenClaw rasterizes the program and supplies the resulting sketch to
an image-conditioned generator~\cite{genclaw}. This reference mixes
object arrangement with large color fills, simplified shading, and
symbolic depictions. The renderer implicitly decides what to preserve
and what to reinterpret: following it too closely can transfer a flat
appearance, while enriching it can alter the intended arrangement.
GenClaw reports related difficulties with open-source conditional
generators and relies on a frontier closed-source renderer~\cite{genclaw}.
A stronger renderer can improve appearance without making structural
transfer explicit. Better planning and better conditioning therefore
address complementary limitations.

Improving the plan might appear to require more instructions about
layout, interactions, and physical support. However, satisfying a list
of spatial rules falls well short of constructing a natural scene.
Even one request admits countless plausible combinations of viewpoint,
scale, depth, occlusion, and context. The agent must supply visual
knowledge that a finite set of planning rules cannot exhaustively
specify. In our experiments, additional scene-design instructions do
not improve compositional accuracy over default text-only planning
on either backbone. Image generators already possess scene-layout
priors learned from large-scale image collections containing natural
photographs. Restricting them to rendering a completed program leaves
this knowledge unused when the layout is formed. We therefore let
the agent \emph{look before coding}: the image generator first proposes
a scene, giving the agent a concrete visual starting point rather
than requiring it to invent the entire arrangement from text.

We introduce \method, a training-free framework combining this
visually grounded planning with explicit structural conditioning.
The agent constructs and revises an editable SVG from the generated
draft and original request, retaining useful scene organization while
addressing semantic mismatches. To convey the plan to synthesis,
we build on FreeControl~\cite{freecontrol25}: one reference pass extracts
attention queries from the rendered SVG for injection during denoising.
The internal features guide structure while allowing visual detail
to develop beyond the schematic depiction. Visual proposals inform
what the program specifies; structural conditioning guides how it
is realized. Table~\ref{tab:design} summarizes these components.

Our contributions are threefold:
\begin{itemize}
\item \textbf{Identifying planning and decoding bottlenecks.}
We distinguish limited scene organization in text-only programs
from schematic appearance transfer and structural reinterpretation
during rendering, motivating better plans and explicit guidance.
\item \textbf{Bringing visual priors into program construction.}
VisCode lets the agent look before coding. Generated proposals
inform editable SVG planning, and one-step structural extraction
and injection connect the revised program to image synthesis.
\item We demonstrate improved compositional accuracy and visual
realism with FLUX and Qwen-Image. Visual grounding benefits the
evaluated decoding routes, including closed-source renderers,
showing its value beyond a particular generator.
\end{itemize}

\begin{figure}[!htbp]
\centering\includegraphics[width=\textwidth]{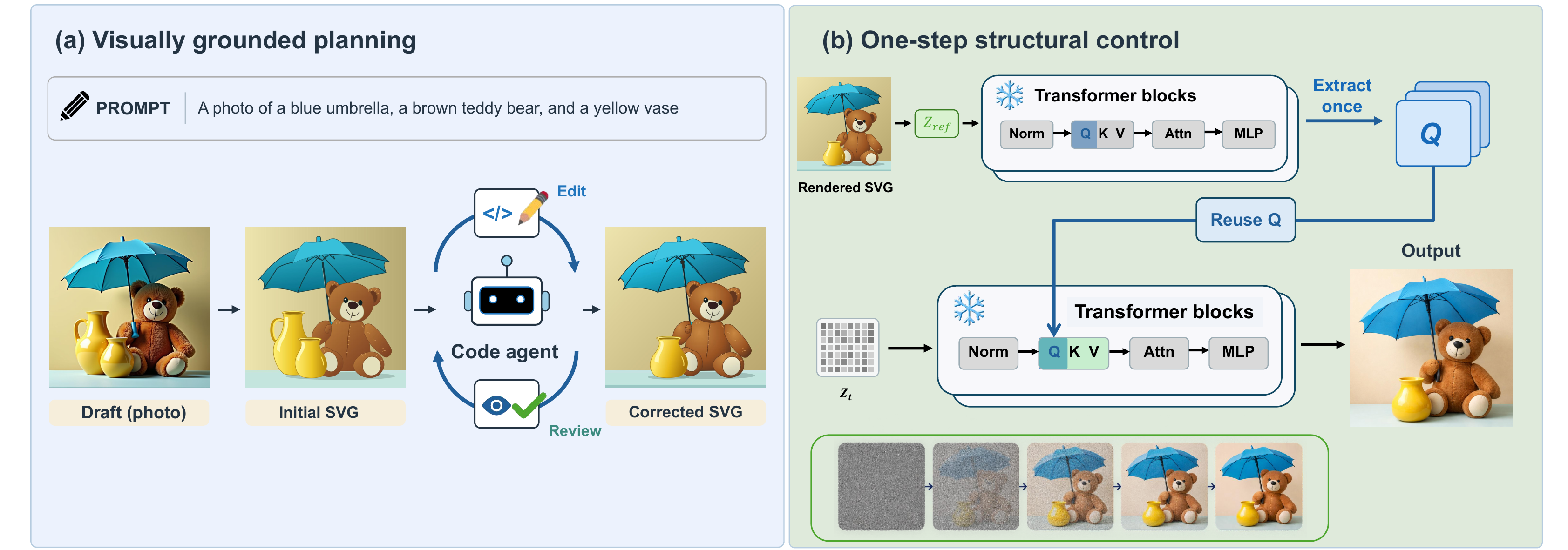}
\caption{\textbf{VisCode overview.}
(a) Visually grounded planning: a generated draft guides SVG
construction, followed by agent review and semantic revision.
The illustrated correction removes a duplicated vase while
retaining the scene organization.
(b) One-step structural control: a reference pass extracts
query features from the revised SVG for injection into
selected attention blocks during denoising in a frozen
pretrained model.}
\label{fig:architecture}
\end{figure}

\section{Related Work}
\paragraph{Agentic and programmatic image generation.}
Recent approaches extend text-to-image generation with explicit
reasoning, executable representations, and refinement~\cite{layoutgpt,lmd,vpgen}.
GenClaw~\cite{genclaw} organizes generation into conceptualization,
code-based sketching, and generative rendering, using programs
such as SVG and HTML as an intermediate canvas.
CoCo~\cite{coco} represents intermediate reasoning as executable
code, renders deterministic drafts, and refines them through
image editing. These approaches make composition inspectable
and editable before final synthesis, allowing agents to express
object placement, quantities, and other visual requirements
through programmatic operations.
Their effectiveness depends on both the scene encoded by the
program and how the generator interprets its rendered depiction.
VisCode studies these two aspects jointly, combining visually
grounded program construction with explicit structural
conditioning for final synthesis.

\paragraph{Visual proposals and editable representations.}
Visual intermediates provide concrete spatial information
that is difficult to specify through text alone~\cite{vectorfusion,svgdreamer}.
DraCo~\cite{draco} generates low-resolution drafts for visual
planning and verification, then corrects semantic misalignments
during refinement.
Editable Visual Design~\cite{editabledesign} combines coding
agents, generated visual assets, and rendering feedback to
construct editable designs.
Vec2Pix~\cite{vec2pix} represents images through hierarchical
vector graphics and uses these representations to support
element-level manipulation and controllable synthesis.
Together, these directions connect visual references with
structured, editable representations~\cite{diffvg}.
VisCode uses a generated scene as a proposal for SVG construction:
the agent retains useful visual organization while revising
the program according to the original request.
The resulting SVG serves as an editable structural reference
for subsequent generation.

\paragraph{Structural control for image synthesis.}
Conditional methods transfer visual structure into synthesized
images~\cite{gligen,adapter,boxdiff}.
ControlNet~\cite{controlnet} learns spatial conditioning from
signals such as edges, depth, and segmentation.
SDEdit~\cite{sdedit} adds noise to a guidance image and denoises
it with a generative prior, balancing input fidelity and
visual realism.
Image-conditioned models such as Kontext~\cite{kontext}
integrate textual and visual context for generation and editing.
At the feature level, Plug-and-Play~\cite{pnp} injects spatial
features and self-attention from a reference image to preserve
its layout during translation~\cite{prompt2prompt,freecontrol24,freeflux}.
FreeControl~\cite{freecontrol25} extracts attention information
in a single reference pass and reuses it during denoising,
enabling structural guidance without task-specific training.
VisCode builds on this one-step control mechanism to connect
agent-written SVGs with frozen image generators.
Its visual proposal and program revision stages construct
the reference used for control, linking scene planning to
feature-level guidance.
\section{VisCode}
\label{sec:method}

\subsection{Overview}
VisCode brings the generator into planning before the program fixes
the layout, then uses the program to guide synthesis
(Figure~\ref{fig:architecture}). The request specifies the content,
a generated draft proposes its scene organization, and an executable
SVG makes the proposal editable. During construction, the draft
informs the arrangement while the request guides revision. During
synthesis, structural features from the rendered program condition a
frozen generator. The SVG thus supplies an editable scene plan rather
than an appearance target to reproduce.

\subsection{Visually Grounded Program Construction}
\label{sec:planning}

\paragraph{Visual scene proposals.}
Given a request $u$, an image generator produces a draft
$d=G_{\mathrm{prior}}(u)$, which is supplied to the code agent
alongside the request.
The agent uses the draft as a reference for viewpoint,
relative scale, depth, object placement, and scene context.
These visual choices inform the coordinates, shapes, and
drawing order of the SVG.
The request remains the semantic target: the draft's counts,
attributes, and relationships are reviewed rather than
automatically reproduced.
This allows a proposal with semantic errors to provide
useful scene organization for program construction.

\paragraph{Program construction and revision.}
We distinguish three planning configurations.
\emph{Text-only SVG} uses a construction policy adapted
from GenClaw~\cite{genclaw}, emphasizing identifiable objects,
distinguishable fills, and limited overlap.
\emph{Scene rules} adds requirements for layout, relative
scale, object interaction and contact, physically plausible
support, and occlusion.
Both construct programs from text alone.
VisCode retains these requirements and additionally provides
the generated draft as a visual reference.

Given $u$ and $d$, the agent constructs an SVG program $P$
and reviews it against the request, revising mismatched
instances, attributes, or relationships.
The draft informs scene organization where the request
leaves visual choices open; when they conflict, the request
takes precedence.
The agent can therefore change object content while
retaining useful viewpoint, supporting surfaces, and
background context.
Construction and review produce the program used for
subsequent structural extraction.
Agent instructions and review details are provided
in Appendix~\ref{app:svg_construction}.

Figure~\ref{fig:program_correction} illustrates instance addition,
removal, and their combination: the agent adds missing laptops,
removes an extra bottle, and adjusts cup and scissors counts while
retaining scene context. Construction and review occur before structural
feature extraction, so subsequent synthesis is conditioned on the
revised program rather than the original draft. The program and its
raster can then be reused across decoders. This separation keeps the
scene plan fixed when comparing how different generators realize it.

\begin{figure}[!htbp]
\centering
\includegraphics[width=.67\linewidth]{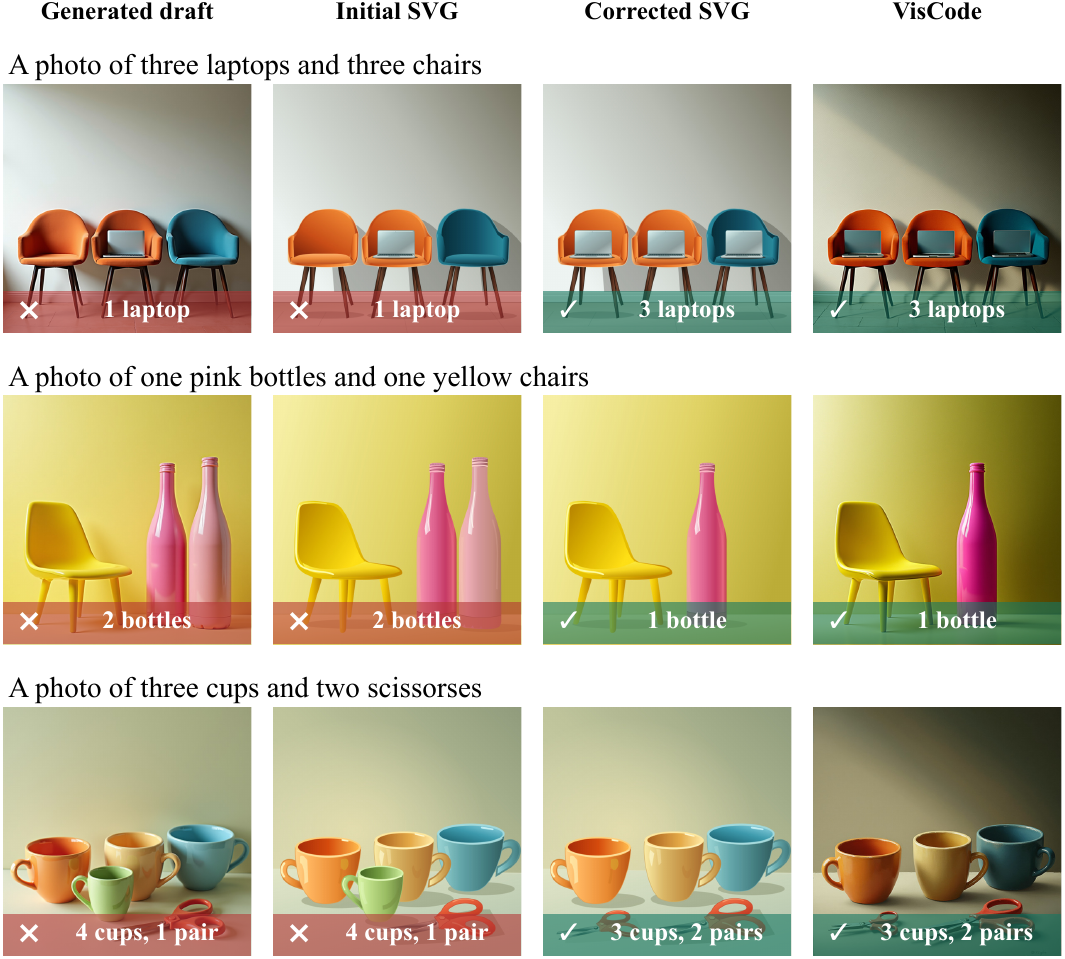}
\caption{\textbf{Program revision before structural injection.}
Generated draft, initial SVG, corrected SVG, and VisCode output.
The rows illustrate instance addition, removal, and their combination.}
\label{fig:program_correction}
\end{figure}

\subsection{Program-Guided Structural Synthesis}
\label{sec:structural_synthesis}
\paragraph{One-step reference extraction.}
The program is rasterized as $r=R(P)$ using a deterministic SVG
renderer. This image contains both the planned arrangement and
simplified fills and shading. Rather than leaving their separation
entirely to an image-conditioned renderer, VisCode extracts internal
features for structural guidance.
Following FreeControl~\cite{freecontrol25}, a single reference pass
at timestep $t_e$ caches attention queries $\{Q_{\mathrm{ref}}^\ell\}$
from selected layers of the frozen generator. The reference is
processed into the model's latent representation, and its queries
are reused without reevaluating the reference branch at each step.
For FLUX, extraction uses $t_e=0.661$ and latent scaling of $0.75$;
for Qwen-Image, it uses $t_e=0.8058$ with reference noise
$\sigma=0.7$ and no additional latent scaling.
These backbone-specific reference settings adapt the extraction
interface without updating the pretrained model parameters.

\paragraph{Query-guided synthesis.}
Let $Q_t^\ell$, $K_t^\ell$, and $V_t^\ell$ denote generation queries,
keys, and values at layer $\ell$ and denoising step $t$. At selected
layers $\mathcal{L}$ and steps $\mathcal{T}$, reference queries replace
generation queries:
\begin{equation}
\widetilde{Q}_t^\ell =
\begin{cases}
Q_{\mathrm{ref}}^\ell, & \ell\in\mathcal{L},\ t\in\mathcal{T},\\
Q_t^\ell, & \text{otherwise}.
\end{cases}
\end{equation}
The corresponding attention operation is summarized as
\begin{equation}
H_t^\ell=\operatorname{softmax}\left(
\frac{\widetilde{Q}_t^\ell(K_t^\ell)^\top}{\sqrt{d_k}}
\right)V_t^\ell,
\end{equation}
where $d_k$ is the query/key dimension; backbone normalization and
positional encoding follow the underlying implementation.
Reference queries guide information aggregation, while keys and values
come from the evolving generation state. This provides structural
guidance through internal features rather than directly transferring
pixel colors or shading, allowing texture, material, and lighting
to develop beyond the SVG depiction. Each selected block receives
its own cached queries; its keys and values are recomputed from the
current hidden states. The resulting attention output propagates to
the next block, where generation continues with the updated state.

We inject into FLUX single-stream blocks 26--37 and Qwen-Image
blocks 40--59. The injection window covers the first 20 denoising
steps.
Outside this window, the generator uses its own queries.
All model weights remain frozen. Additional configuration details
are provided in Appendix~\ref{app:structural_conditioning}.

\begin{figure}[!htbp]
\centering
\includegraphics[width=\textwidth]{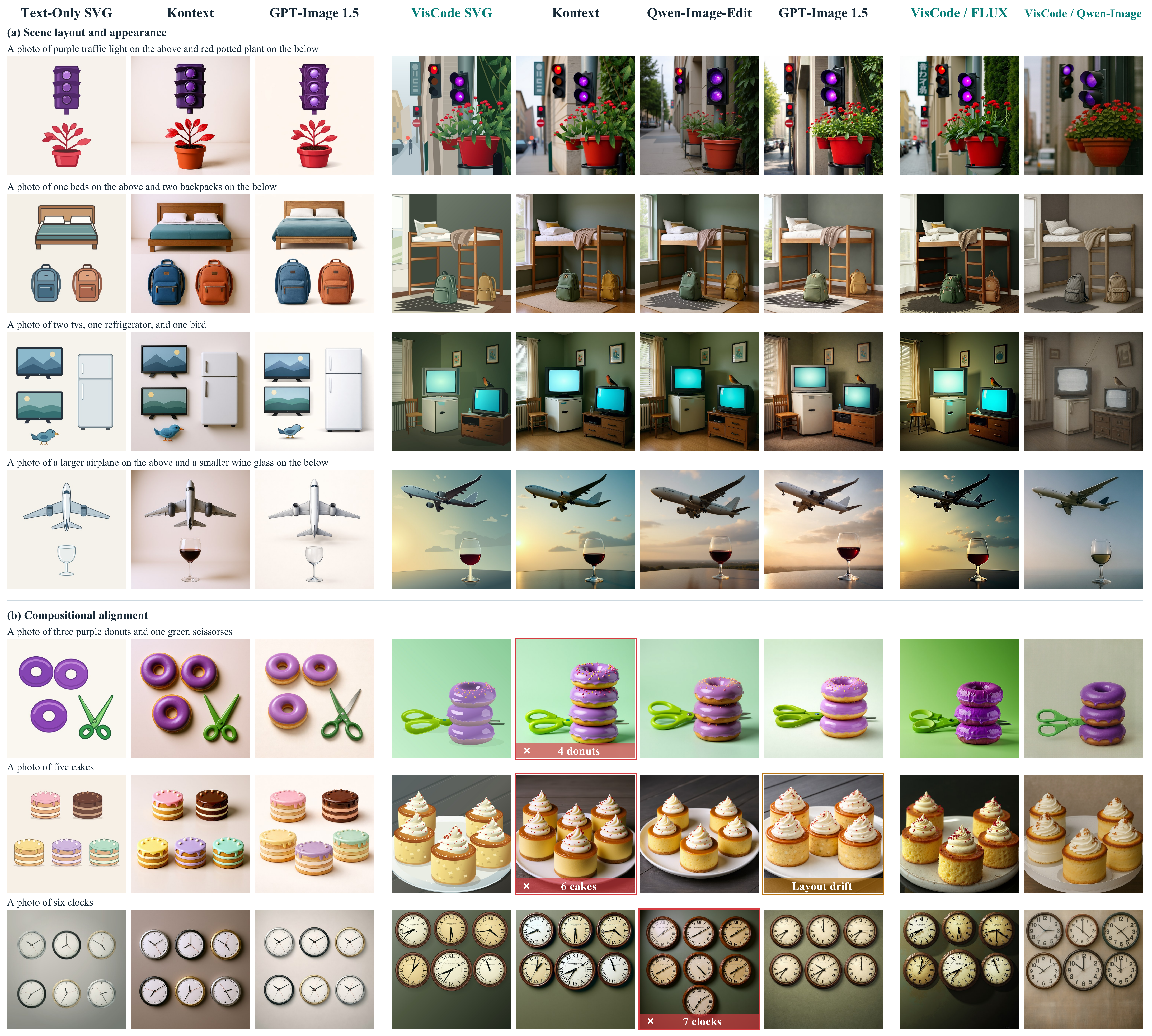}
\caption{\textbf{Planning and decoding on GenEval++.}
(a) Visually grounded SVGs introduce scene context, depth, and interactions.
(b) Structural injection preserves the illustrated counts and arrangements
more faithfully than image-based rendering. In-image annotations mark discrepancies.}
\label{fig:qualitative}
\end{figure}

\section{Experiments}
\label{sec:experiments}
\begin{table}[!htbp]
\centering
\footnotesize
\setlength{\tabcolsep}{4pt}
\caption{\textbf{Compositional accuracy on GenEval++ (\%).}
Text-only and Grounded denote the SVG planning strategies.}
\label{tab:geneval}
\resizebox{\textwidth}{!}{%
\begin{tabular}{llrrrrrrrr}
\toprule
System & Plan
& Count & Color & Color/Count & Color/Pos
& Pos/Count & Pos/Size & Multi-Count & Overall \\
\midrule
FLUX.1-dev & None
& 52.50 & 30.00 & 12.50 & 32.50 & 10.00 & 47.50 & 17.50 & 28.93 \\
Kontext & Text-only
& 22.50 & 25.00 & 32.50 & 32.50 & 40.00 & 50.00 & 25.00 & 32.50 \\
Kontext & Grounded
& 40.00 & 42.50 & 52.50 & 35.00 & 42.50 & 20.00 & 45.00 & 39.64 \\
VisCode / FLUX & Text-only
& 50.00 & 42.50 & 35.00 & 42.50 & 42.50 & 55.00 & 27.50 & 42.14 \\
\rowcolor[gray]{0.93}
VisCode / FLUX & Grounded
& 65.00 & 30.00 & 47.50 & 47.50 & 57.50 & 42.50 & 40.00
& \textbf{47.14} \\
\midrule
Qwen-Image & None
& 67.50 & 70.00 & 75.00 & 55.00 & 60.00 & 60.00 & 50.00 & 62.50 \\
Qwen-Edit & Text-only
& 60.00 & 57.50 & 60.00 & 45.00 & 67.50 & 67.50 & 70.00 & 61.07 \\
Qwen-Edit & Grounded
& 65.00 & 70.00 & 62.50 & 55.00 & 65.00 & 35.00 & 80.00 & 61.79 \\
VisCode / Qwen & Text-only
& 62.50 & 42.50 & 70.00 & 60.00 & 77.50 & 65.00 & 47.50 & 60.71 \\
\rowcolor[gray]{0.93}
VisCode / Qwen & Grounded
& 67.50 & 67.50 & 72.50 & 70.00 & 75.00 & 57.50 & 55.00
& \textbf{66.43} \\
\midrule
GPT-Image-1.5 & None
& 85.00 & 77.50 & 82.50 & 47.50 & 50.00 & 67.50 & 77.50 & 69.64 \\
GPT-Image-1.5 & Text-only
& 62.50 & 57.50 & 72.50 & 62.50 & 82.50 & 70.00 & 77.50 & 69.29 \\
\rowcolor[gray]{0.93}
GPT-Image-1.5 & Grounded
& 90.00 & 82.50 & 82.50 & 57.50 & 75.00 & 60.00 & 77.50
& \textbf{75.00} \\
\bottomrule
\end{tabular}%
}
\end{table}

\subsection{Evaluation Setup}
\paragraph{Benchmarks and methods.}
GenEval++~\cite{echo4o} contains 280 prompts in seven categories,
evaluated with GPT-4.1. GenEval~\cite{geneval} contains 553 prompts
in six categories.
Both report mean category accuracy as Overall.
SpatialGenEval~\cite{spatialgeneval} covers ten categories and uses
Qwen2.5-VL-72B. We compare direct generation, FLUX and Qwen-Image
injection, and rendering with Kontext, Qwen-Image-Edit, and GPT-Image-1.5.
Planning comparisons fix the decoder; decoding comparisons share SVGs.
GenEval additionally compares Canny ControlNet and SVG-region-conditioned
EliGen~\cite{eligen}. SpatialGenEval uses text-only SVGs; its direct-generation
baselines are from the benchmark paper. Implementation details are
in Appendix~\ref{app:implementation}.

\subsection{Compositional Generation on GenEval++}
\label{sec:genevalpp}
\paragraph{Overall performance.}
VisCode achieves 47.14\% with FLUX and 66.43\% with Qwen-Image,
improving over direct generation by 18.21 and 3.93 points
(Table~\ref{tab:geneval}). Joint constraints benefit particularly:
FLUX Pos/Count rises from 10.00\% to 57.50\%, and Color/Count
from 12.50\% to 47.50\%. Qwen-Image improves both Color/Pos and
Pos/Count by 15.00 points, showing better realization of requests
with multiple simultaneous requirements.

\paragraph{Visual grounding across decoders.}
Grounded planning improves Overall over text-only planning in all
five decoding routes: FLUX injection rises from 42.14\% to 47.14\%,
Kontext from 32.50\% to 39.64\%, and GPT-Image-1.5 from 69.29\%
to 75.00\%, with gains also for both Qwen routes.
The trend across injection and rendering indicates that visual
proposals improve program references beyond a particular decoder.
Figure~\ref{fig:qualitative}(a) shows the resulting scene context,
support, depth, and interactions, supporting the use of generative
visual knowledge during program construction.

\paragraph{Structural injection versus rendering.}
With the same grounded SVGs, FLUX injection exceeds Kontext by
7.50 points, and Qwen injection exceeds Qwen-Image-Edit by 4.64.
In Figure~\ref{fig:qualitative}(b), rendering changes counts or
occlusion relationships, whereas the displayed VisCode outputs
retain the corresponding program arrangements.
Planning and decoding thus provide complementary benefits:
visual grounding improves the reference, and structural injection
guides its realization.

\clearpage
\begin{table}[!htbp]
\centering
\footnotesize
\setlength{\tabcolsep}{4pt}
\caption{\textbf{Compositional accuracy on GenEval (\%).}
Grounded methods share the same SVG references.
Shading marks the highest Overall within each backbone.}
\label{tab:geneval_control}

\resizebox{\textwidth}{!}{%
\begin{tabular}{lllrrrrrrr}
\toprule
Backbone & Method & Plan
& Single Obj. & Two Obj. & Counting & Colors
& Position & Color Attr. & Overall \\
\midrule
FLUX
& Direct generation & --
& 98.75 & 86.87 & 70.00 & 75.53 & 18.00 & 48.00 & 66.19 \\
& Kontext & Text-only
& 90.00 & 59.60 & 53.75 & 79.79 & 38.00 & 51.00 & 62.02 \\
& VisCode & Text-only
& 96.25 & 69.70 & 76.25 & 76.60 & 43.00 & 53.00 & 69.13 \\
& Canny ControlNet & Grounded
& 98.75 & 83.84 & 80.00 & 82.98 & 42.00 & 43.00 & 71.76 \\
& EliGen & Grounded
& 92.50 & 62.63 & 61.25 & 61.70 & 47.00 & 54.00 & 63.18 \\
\rowcolor[gray]{0.93}
& \textbf{VisCode} & Grounded
& 100.00 & 88.89 & 80.00 & 73.40 & 56.00 & 49.00
& \textbf{74.55} \\
\midrule
Qwen-Image
& Direct generation & --
& 100.00 & 93.94 & 86.25 & 89.36 & 75.00 & 74.00 & 86.43 \\
& Qwen-Image-Edit & Text-only
& 72.50 & 28.28 & 31.25 & 61.70 & 30.00 & 23.00 & 41.12 \\
& VisCode & Text-only
& 97.50 & 91.92 & 90.00 & 79.79 & 89.00 & 75.00 & 87.20 \\
& Canny ControlNet & Grounded
& 98.75 & 93.94 & 90.00 & 87.23 & 88.00 & 71.00 & 88.15 \\
\rowcolor[gray]{0.93}
& \textbf{VisCode} & Grounded
& 98.75 & 96.97 & 93.75 & 91.49 & 92.00 & 78.00
& \textbf{91.83} \\
\bottomrule
\end{tabular}%
}
\end{table}

\begin{figure}[!htbp]
\centering
\includegraphics[width=.74\linewidth]
{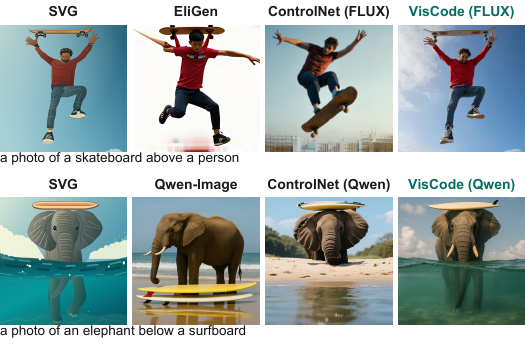}
\caption{\textbf{Structural control on GenEval.}
VisCode retains the raised-arm pose and overhead skateboard (top) and the SVG's split-water composition (bottom).}
\label{fig:geneval_control_qualitative}
\end{figure}

\subsection{Structural Control on GenEval}
\label{sec:geneval_control}
\paragraph{Compositional performance.}
VisCode reaches 74.55\% with FLUX and 91.83\% with Qwen-Image,
exceeding direct generation by 8.36 and 5.40 points
(Table~\ref{tab:geneval_control}). Grounded planning also outperforms
text-only planning on both backbones. FLUX Position increases from
18.00\% with direct generation to 43.00\% with text-only planning
and 56.00\% with grounding; Qwen scores are 75.00\%, 89.00\%,
and 92.00\%. The gains therefore extend to a fixed, open-model
evaluation pipeline without a generative VLM judge.

\paragraph{Alternative structural controls.}
From the same grounded SVGs, we derive Canny maps for ControlNet
and entity regions for EliGen. VisCode exceeds Canny ControlNet
by 2.79 points with FLUX and 3.67 with Qwen, and exceeds EliGen
by 11.37 points on FLUX. Position improves over Canny from
42.00\% to 56.00\% and from 88.00\% to 92.00\%, respectively.
Under the same SVGs, FLUX query injection also achieves higher instance recall at IoU 0.5 than Canny and EliGen (85.59\% vs. 80.87\% and 73.86\%, Table~\ref{tab:app_structure}). Figure~\ref{fig:geneval_control_qualitative} illustrates how the controls differ in transferring the reference layout.

\clearpage
\begin{table}[!htbp]
\centering\footnotesize\setlength{\tabcolsep}{6pt}
\caption{\textbf{SpatialGenEval accuracy (\%).}
Selected categories; Overall averages all ten.
Full results appear in Table~\ref{tab:spatial_full}.}
\label{tab:spatial}
\resizebox{.74\linewidth}{!}{%
\begin{tabular}{lrrrr}
\toprule
System & Position & Layout & Proximity & Overall\\
\midrule
FLUX & 50.0 & 66.7 & 62.9 & 56.5\\
Kontext & 49.0 & 63.3 & 62.8 & 54.7\\
\rowcolor[gray]{0.93}
VisCode / FLUX & 57.1 & 67.5 & 64.5 & \textbf{57.7}\\
\midrule
Qwen-Image & 55.6 & 69.7 & 67.7 & 60.6\\
Qwen-Image-Edit & 53.5 & 66.1 & 65.0 & 56.9\\
\rowcolor[gray]{0.93}
VisCode / Qwen & 55.7 & 70.3 & 69.5 & \textbf{61.5}\\
\bottomrule
\end{tabular}}
\end{table}

\begin{figure}[!htbp]
\centering
\includegraphics[width=.625\linewidth]{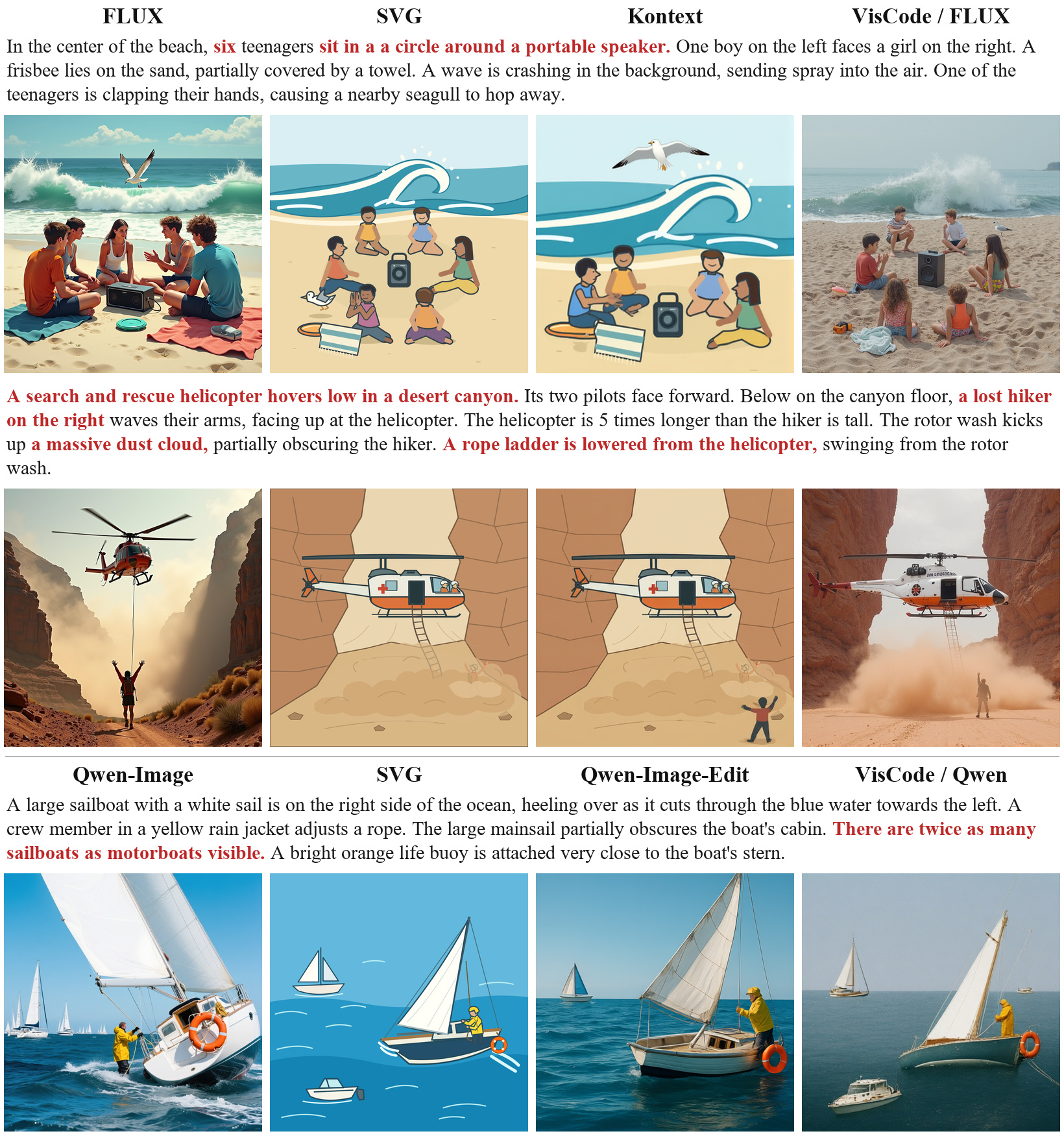}
\caption{\textbf{SpatialGenEval examples.} Red text highlights the
spatial requirements emphasized in each comparison.}
\label{fig:spatial_qualitative}
\end{figure}

\subsection{Spatial Generation}
\label{sec:spatial}
On the broader spatial requirements of SpatialGenEval,
injection achieves 57.7\% with FLUX and 61.5\% with Qwen,
exceeding Kontext and Qwen-Image-Edit by 3.0 and 4.6 points
(Table~\ref{tab:spatial}). Position rises from 49.0\% to 57.1\%
and from 53.5\% to 55.7\%, respectively; Layout and Proximity
also improve. Both injection configurations exceed the reported
direct-generation Overall. Gains vary by relation: FLUX injection
is below Kontext on Occlusion (full results in
Table~\ref{tab:spatial_full}). Figure~\ref{fig:spatial_qualitative}
illustrates successful relative-scale, placement, and occlusion
cases. These results extend the interface's effectiveness to
more varied spatial constraints.

\subsection{Ablation Studies}
\label{sec:ablation}
Table~\ref{tab:ablation} compares reference construction on
GenEval++, fixing injection settings within each backbone.

\paragraph{Instructions versus visual proposals.}
Adding scene rules reduces FLUX Overall from 42.14\% to 39.64\%
and changes Qwen from 60.71\% to 60.36\%. FLUX gains in
Pos/Count and Color/Count accompany a Counting drop from 50.00\%
to 42.50\%; more explicit instructions do not improve overall
composition. Grounded planning instead reaches 47.14\% and 66.43\%,
exceeding rules by 7.50 and 6.07 points. A concrete visual proposal
provides guidance beyond a longer list of verbal requirements.

\paragraph{Drafts versus program references.}
Direct draft injection obtains 25.71\% with FLUX and 55.36\%
with Qwen, below direct generation (28.93\% and 62.50\%).
Using the agent-constructed and revised SVG raises accuracy to
47.14\% and 66.43\%, gains of 21.43 and 11.07 points.
Simply reusing a generated image's structure is therefore insufficient.
The program-mediated stage combines visual interpretation,
construction, and revision to prepare the reference.
Figure~\ref{fig:program_correction} illustrates content changes
within the proposed scene, with revised counts retained in the outputs.

\begin{table}[!htbp]
\centering
\footnotesize
\setlength{\tabcolsep}{6pt}
\caption{\textbf{Reference construction ablation
on GenEval++ (\%).}
Scene rules add layout, interaction, and support instructions.}
\label{tab:ablation}
\resizebox{.735\linewidth}{!}{%
\begin{tabular}{lrrrr}
\toprule
Configuration & Count & Pos/Count & Color/Count & Overall \\
\midrule
\multicolumn{5}{l}{\textit{FLUX}} \\
Direct generation & 52.50 & 10.00 & 12.50 & 28.93 \\
Draft injection & 40.00 & 12.50 & 10.00 & 25.71 \\
Text-only SVG & 50.00 & 42.50 & 35.00 & 42.14 \\
\quad + Scene rules & 42.50 & 47.50 & 45.00 & 39.64 \\
\rowcolor[gray]{0.93}
VisCode & 65.00 & 57.50 & 47.50 & \textbf{47.14} \\
\midrule
\multicolumn{5}{l}{\textit{Qwen-Image}} \\
Direct generation & 67.50 & 60.00 & 75.00 & 62.50 \\
Draft injection & 75.00 & 27.50 & 25.00 & 55.36 \\
Text-only SVG & 62.50 & 77.50 & 70.00 & 60.71 \\
\quad + Scene rules & 55.00 & 70.00 & 72.50 & 60.36 \\
\rowcolor[gray]{0.93}
VisCode & 67.50 & 75.00 & 72.50 & \textbf{66.43} \\
\bottomrule
\end{tabular}%
}
\end{table}

\subsection{Visual Quality}
\label{sec:photorealism}
We evaluate GenEval++ images with GPT-6-Luna photographic-realism
preferences and prompt-conditioned ImageReward~\cite{imagereward}.
Each of nine comparisons has 280 pairs, judged in both orders with
method identities hidden. Consistent choices count as Win/Loss;
disagreements and double ties are Inconsistent. ImageReward intervals
use 10,000 prompt-level bootstrap resamples. Full evaluation details
and paired statistics are in Appendix~\ref{app:visual_quality}.

\begin{figure}[!htbp]
\centering
\includegraphics[width=\textwidth]{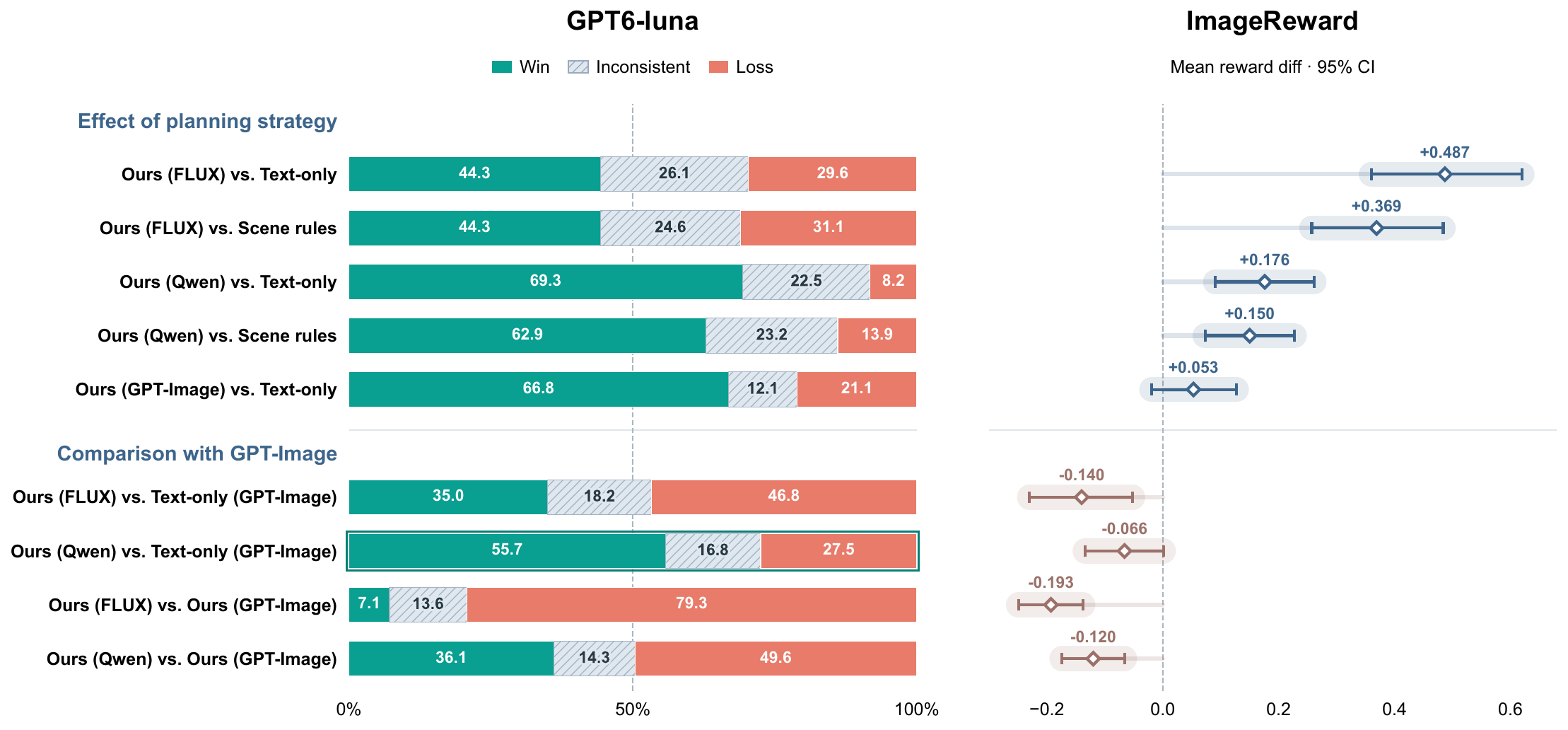}
\caption{\textbf{Visual-quality comparisons.} Upper: planning within
each decoder. Lower: comparisons against GPT-Image-1.5.
Left: GPT-6-Luna preferences. Right: mean ImageReward differences
with 95\% confidence intervals; positive values favor the first configuration.}
\label{fig:photorealism}
\end{figure}

\paragraph{Visual planning improves perceptual quality.}
Visually grounded planning receives more wins than losses
in all five fixed-decoder comparisons
(Figure~\ref{fig:photorealism}, upper).
Mean ImageReward also increases over text-only planning
for all three generators and over scene-rule planning
for both open-weight backbones.
Together with Figure~\ref{fig:qualitative}(a), these
results show that visual proposals improve not only
compositional accuracy but also the perceptual quality
of the generated scenes.

\clearpage

\paragraph{Comparison with GPT-Image-1.5.}
With visually grounded planning, Qwen-Image receives
more consistent preferences than GPT-Image-1.5 with
text-only planning in VLM-judged visual realism:
55.7\% wins versus 27.5\% losses
(Figure~\ref{fig:photorealism}, lower).
Its mean ImageReward score also approaches that of
this closed-source configuration (1.221 versus 1.287).
Together, these results highlight how visually grounded
planning helps an open-weight generator compete with
a frontier closed-source renderer, achieving higher
VLM-judged realism preferences.
\section{Conclusion}
We presented VisCode, a training-free framework that
brings generative visual priors into editable SVG planning
and connects the resulting programs to image synthesis
through explicit structural conditioning.
Its central insight is that the generator's visual
knowledge should inform scene organization before
the program fixes the layout.
The agent constructs and revises this visual proposal
under the request, while one-step query extraction
and injection guide synthesis beyond the sketch's
schematic appearance.
Experiments across backbones and decoding routes
demonstrate improvements in compositional accuracy
and visual quality.
Together, the results highlight two complementary
requirements for agentic image generation:
constructing a useful scene plan and faithfully
realizing it without inheriting its drawing style.

\paragraph{Limitations.}
Draft generation, program construction and revision,
and reference-feature extraction introduce additional
computational overhead.
Structural injection preserves major objects and
overall arrangements more reliably than very small
instances, which can disappear during synthesis,
as illustrated by the helicopter example in
Figure~\ref{fig:spatial_qualitative}.
Extending this control to finer-scale structures
while reducing pipeline cost remains a direction for future work.

\clearpage
{\small\bibliographystyle{ieeenat_fullname}\bibliography{references}}

@article{genclaw,
 title={{GenClaw}: Code-Driven Agentic Image Generation},
 author={Junyan Ye and Jun He and Zilong Huang and Dongzhi Jiang and Xuan Yang and Rui Chen and Weijia Li},
 journal={arXiv preprint arXiv:2605.30248}, year={2026}, url={https://arxiv.org/abs/2605.30248}}

@article{coco,
 title={{CoCo}: Code as {CoT} for Text-to-Image Preview and Rare Concept Generation},
 author={Haodong Li and Chunmei Qing and Huanyu Zhang and Dongzhi Jiang and Yihang Zou and Hongbo Peng and Dingming Li and Yuhong Dai and ZePeng Lin and Juanxi Tian and Yi Zhou and Siqi Dai and Jingwei Wu},
 journal={arXiv preprint arXiv:2603.08652}, year={2026}, url={https://arxiv.org/abs/2603.08652}}

@article{draco,
 title={{DraCo}: Draft as {CoT} for Text-to-Image Preview and Rare Concept Generation},
 author={Dongzhi Jiang and Renrui Zhang and Haodong Li and Zhuofan Zong and Ziyu Guo and Jun He and Claire Guo and Junyan Ye and Rongyao Fang and Weijia Li and Rui Liu and Hongsheng Li},
 journal={arXiv preprint arXiv:2512.05112}, year={2025}, url={https://arxiv.org/abs/2512.05112}}

@article{vec2pix,
 title={Controlling Your Image via Simplified Vector Graphics},
 author={Lanqing Guo and Xi Liu and Yufei Wang and Zhihao Li and Siyu Huang},
 journal={arXiv preprint arXiv:2602.14443}, year={2026}, url={https://arxiv.org/abs/2602.14443}}

@inproceedings{freecontrol25,
 title={{FreeControl}: Efficient, Training-Free Structural Control via One-Step Attention Extraction},
 author={Jiang Lin and Xinyu Chen and Song Wu and Zhiqiu Zhang and Jizhi Zhang and Ye Wang and Qiang Tang and Qian Wang and Jian Yang and Zili Yi},
 booktitle={Advances in Neural Information Processing Systems}, volume={38}, year={2025},
 url={https://proceedings.neurips.cc/paper_files/paper/2025/hash/00ed9ab006311be67879ecef8f80d7c5-Abstract-Conference.html}}

@inproceedings{freecontrol24,
 title={{FreeControl}: Training-Free Spatial Control of Any Text-to-Image Diffusion Model with Any Condition},
 author={Sicheng Mo and Fangzhou Mu and Kuan Heng Lin and Yanli Liu and Bochen Guan and Yin Li and Bolei Zhou},
 booktitle={Proceedings of the IEEE/CVF Conference on Computer Vision and Pattern Recognition}, year={2024}, url={https://arxiv.org/abs/2312.07536}}

@inproceedings{freeflux,
 title={{FreeFlux}: Understanding and Exploiting Layer-Specific Roles in {RoPE}-Based {MMDiT} for Versatile Image Editing},
 author={Tianyi Wei and Yifan Zhou and Dongdong Chen and Xingang Pan},
 booktitle={Proceedings of the IEEE/CVF International Conference on Computer Vision}, year={2025}, url={https://arxiv.org/abs/2503.16153}}

@inproceedings{spatialgeneval,
 title={Everything in Its Place: Benchmarking Spatial Intelligence of Text-to-Image Models},
 author={Zengbin Wang and Xuecai Hu and Yong Wang and Feng Xiong and Man Zhang and Xiangxiang Chu},
 booktitle={International Conference on Learning Representations}, year={2026}, url={https://arxiv.org/abs/2601.20354}}

@article{echo4o,
 title={{Echo-4o}: Harnessing the Power of {GPT-4o} Synthetic Images for Improved Image Generation},
 author={Junyan Ye and Dongzhi Jiang and Zihao Wang and Leqi Zhu and Zhenghao Hu and Zilong Huang and Jun He and Zhiyuan Yan and Jinghua Yu and Hongsheng Li and Conghui He and Weijia Li},
 journal={arXiv preprint arXiv:2508.09987}, year={2025}, url={https://arxiv.org/abs/2508.09987}}

@article{kontext,
 title={{FLUX.1 Kontext}: Flow Matching for In-Context Image Generation and Editing in Latent Space},
 author={{Black Forest Labs} and Stephen Batifol and Andreas Blattmann and Frederic Boesel and Saksham Consul and Cyril Diagne and Tim Dockhorn and Jack English and Zion English and Patrick Esser and Sumith Kulal and Kyle Lacey and Yam Levi and Cheng Li and Dominik Lorenz and Jonas M{\"u}ller and Dustin Podell and Robin Rombach and Harry Saini and Axel Sauer and Luke Smith},
 journal={arXiv preprint arXiv:2506.15742}, year={2025}, url={https://arxiv.org/abs/2506.15742}}

@inproceedings{controlnet,
 title={Adding Conditional Control to Text-to-Image Diffusion Models},
 author={Lvmin Zhang and Anyi Rao and Maneesh Agrawala},
 booktitle={Proceedings of the IEEE/CVF International Conference on Computer Vision}, year={2023}, url={https://arxiv.org/abs/2302.05543}}

@inproceedings{sdedit,
 title={{SDEdit}: Guided Image Synthesis and Editing with Stochastic Differential Equations},
 author={Chenlin Meng and Yutong He and Yang Song and Jiaming Song and Jiajun Wu and Jun-Yan Zhu and Stefano Ermon},
 booktitle={International Conference on Learning Representations}, year={2022}, url={https://arxiv.org/abs/2108.01073}}

@inproceedings{pnp,
 title={Plug-and-Play Diffusion Features for Text-Driven Image-to-Image Translation},
 author={Narek Tumanyan and Michal Geyer and Shai Bagon and Tali Dekel},
 booktitle={Proceedings of the IEEE/CVF Conference on Computer Vision and Pattern Recognition}, year={2023}, url={https://arxiv.org/abs/2211.12572}}

@article{editabledesign,
 title={Editable Visual Design},
 author={Junyan Ye and Wei Liu and Dongzhi Jiang and Zichen Wen and HaoDong Li and Zhutao Lv and Jiaxin Lin and Jinhua Yu and Jun He and Zilong Huang and Rui Chen and Weijia Li},
 journal={arXiv preprint arXiv:2609.04034}, year={2026}, url={https://arxiv.org/abs/2609.04034}}

@inproceedings{layoutgpt,
 title={{LayoutGPT: Compositional Visual Planning and Generation with Large Language Models}},
 author={Weixi Feng and Wanrong Zhu and Tsu-jui Fu and Varun Jampani and Arjun Akula and Xuehai He and Sugato Basu and Xin Eric Wang and William Yang Wang},
 booktitle={Advances in Neural Information Processing Systems}, year={2023},
 url={https://arxiv.org/abs/2305.15393}}

@article{lmd,
 title={{LLM-grounded Diffusion: Enhancing Prompt Understanding of Text-to-Image Diffusion Models with Large Language Models}},
 author={Long Lian and Boyi Li and Adam Yala and Trevor Darrell},
 journal={Transactions on Machine Learning Research}, year={2024},
 url={https://arxiv.org/abs/2305.13655}}

@inproceedings{vpgen,
 title={{Visual Programming for Text-to-Image Generation and Evaluation}},
 author={Jaemin Cho and Abhay Zala and Mohit Bansal},
 booktitle={Advances in Neural Information Processing Systems}, year={2023},
 url={https://arxiv.org/abs/2305.15328}}

@inproceedings{gligen,
 title={{GLIGEN: Open-Set Grounded Text-to-Image Generation}},
 author={Yuheng Li and Haotian Liu and Qingyang Wu and Fangzhou Mu and Jianwei Yang and Jianfeng Gao and Chunyuan Li and Yong Jae Lee},
 booktitle={Proceedings of the IEEE/CVF Conference on Computer Vision and Pattern Recognition}, year={2023},
 url={https://arxiv.org/abs/2301.07093}}

@inproceedings{boxdiff,
 title={{BoxDiff: Text-to-Image Synthesis with Training-Free Box-Constrained Diffusion}},
 author={Jinheng Xie and Yuexiang Li and Yawen Huang and Haozhe Liu and Wentian Zhang and Yefeng Zheng and Mike Zheng Shou},
 booktitle={Proceedings of the IEEE/CVF International Conference on Computer Vision}, year={2023},
 url={https://arxiv.org/abs/2307.10816}}

@inproceedings{adapter,
 title={{T2I-Adapter: Learning Adapters to Dig out More Controllable Ability for Text-to-Image Diffusion Models}},
 author={Chong Mou and Xintao Wang and Liangbin Xie and Yanze Wu and Jian Zhang and Zhongang Qi and Ying Shan},
 booktitle={Proceedings of the AAAI Conference on Artificial Intelligence}, year={2024},
 url={https://arxiv.org/abs/2302.08453}}

@inproceedings{prompt2prompt,
 title={{Prompt-to-Prompt Image Editing with Cross Attention Control}},
 author={Amir Hertz and Ron Mokady and Jay Tenenbaum and Kfir Aberman and Yael Pritch and Daniel Cohen-Or},
 booktitle={International Conference on Learning Representations}, year={2023},
 url={https://arxiv.org/abs/2208.01626}}

@inproceedings{vectorfusion,
 title={{VectorFusion: Text-to-SVG by Abstracting Pixel-Based Diffusion Models}},
 author={Ajay Jain and Amber Xie and Pieter Abbeel},
 booktitle={Proceedings of the IEEE/CVF Conference on Computer Vision and Pattern Recognition}, year={2023},
 url={https://arxiv.org/abs/2211.11319}}

@inproceedings{svgdreamer,
 title={{SVGDreamer: Text Guided SVG Generation with Diffusion Model}},
 author={Ximing Xing and Haitao Zhou and Chuang Wang and Jing Zhang and Dong Xu and Qian Yu},
 booktitle={Proceedings of the IEEE/CVF Conference on Computer Vision and Pattern Recognition}, year={2024},
 url={https://arxiv.org/abs/2312.16476}}

@inproceedings{geneval,
 title={{GenEval: An Object-Focused Framework for Evaluating Text-to-Image Alignment}},
 author={Dhruba Ghosh and Hanna Hajishirzi and Ludwig Schmidt},
 booktitle={Advances in Neural Information Processing Systems}, year={2023},
 url={https://arxiv.org/abs/2310.11513}}

@inproceedings{imagereward,
 title={{ImageReward: Learning and Evaluating Human Preferences for Text-to-Image Generation}},
 author={Jiazheng Xu and Xiao Liu and Yuchen Wu and Yuxuan Tong and Qinkai Li and Ming Ding and Jie Tang and Yuxiao Dong},
 booktitle={Advances in Neural Information Processing Systems}, year={2023},
 url={https://arxiv.org/abs/2304.05977}}

@article{diffvg,
 title={Differentiable Vector Graphics Rasterization for Editing and Learning},
 author={Tzu-Mao Li and Michal Luk{\'a}{\v c} and Micha{\"e}l Gharbi and Jonathan Ragan-Kelley},
 journal={ACM Transactions on Graphics}, volume={39}, number={6}, year={2020},
 url={https://cseweb.ucsd.edu/~tzli/diffvg/}}

@article{eligen,
  title   = {{EliGen}: Entity-Level Controlled Image Generation with Regional Attention},
  author  = {Zhang, Hong and Duan, Zhongjie and Wang, Xingjun and Chen, Yingda and Zhang, Yu},
  journal = {arXiv preprint arXiv:2501.01097},
  year    = {2025}
}

\clearpage

\appendix
\section{Visually Grounded SVG Planning}
\label{app:implementation}\label{app:svg_construction}\label{app:agent}
\subsection{Planning configurations}
The generator proposes a layout where the request leaves visual choices open.
In the umbrella, bear, and vase example, the draft contains an extra vase but establishes the bear's grip on the umbrella, their relative scale, and the surface supporting the vase. The agent can retain these choices and correct the vase count in the SVG.

\paragraph{Text-only.}
Following the planning strategy adapted from GenClaw~\cite{genclaw}, the agent links instances, attributes, and relations to phrases in the request, then sets the position, scale, and drawing order of each instance. Stable node IDs support local revision. Simple outlines, distinct fills, and limited overlap keep instances recognizable and countable. Even when objects interact, this policy favors side-by-side placement or slight overlap.

\paragraph{+ Scene rules.}
Given the same text, the agent additionally specifies support surfaces, contact points, depth ordering, and relative scale. It checks whether these relations are visible from the chosen viewpoint. Explicit size, distance, and occlusion constraints take precedence. When scale is unspecified, the agent may enlarge key instances to keep counts and attributes legible.

\paragraph{Grounded.}
We retain the scene rules and use FLUX to generate a draft from the original request before constructing the SVG. A single draft supplies a joint proposal for viewpoint, pose, scale, and placement. For example, the size and support of an existing instance help determine where to add a missing one. The draft informs initial construction. Subsequent checks compare the visible contents of the current SVG with the original request.

\subsection{From initial program to reusable reference}
All three configurations use GPT-6.1-Sol, with at most three checks and three revisions per example. Grounded planning proceeds as follows.
\begin{enumerate}
\item \textbf{Draw.} Use the reference's positions, viewpoint, and depth
to construct an opaque, editable $1024\times1024$ SVG with stable object
IDs, vector elements, and local resources.
\item \textbf{Observe.} Render with CairoSVG and inspect only the PNG.
List recognizable objects, counts, colors, materials, occlusions, and
contact relations, marking uncertain observations.
\item \textbf{Check.} Compare the original request, PNG, and observation
record. Quote each relevant phrase and identify its visual evidence.
Explicitly requested relations take precedence over conventional scene
assumptions.
\item \textbf{Revise.} Modify the relevant nodes, render again, and
recheck within the remaining budget. Checking and revision use the
current sketch and associated text, without revisiting the generated
reference or inspecting the final synthesized image.
\end{enumerate}

If the draft already satisfies the request, the agent still converts it to an editable program. Once the initial rendering passes verification, it can be used directly for feature extraction. Figure~\ref{fig:program_correction} illustrates three revisions: adding two laptops to the chair scene, removing an extra bottle, and reducing the cup count while adding scissors. We save the request, SVG, raster, verification record, and final review status. Reusing the same program across decoders holds the scene plan fixed.

\section{From SVG to Image}
\subsection{Reference extraction and query injection}
\label{app:injection}\label{app:structural_conditioning}
The RGB sketch is resized to the generation resolution and encoded using
the mode of the VAE posterior. For FLUX, latents are shifted and scaled
according to the VAE configuration, multiplied by $0.75$, and packed.
For Qwen-Image, latents are normalized per channel and mixed with
Gaussian noise:
\begin{equation}
z_{\mathrm{ref}}=0.3z+0.7\epsilon,
\qquad \epsilon\sim\mathcal{N}(0,I).
\end{equation}
Noise is sampled on the CPU in float32 with seed 42 and then cast to
bfloat16.

Following FreeControl~\cite{freecontrol25}, a single reference pass caches image queries at each selected layer,
before query normalization and rotary positional encoding. During the
first 20 denoising steps, the cached queries replace the current image
queries at the corresponding layers. Text queries, keys, and values are
computed along the generation trajectory. For Qwen-Image, replacement
is applied only to the positive conditioning branch of classifier-free
guidance.

Each selected layer reuses its own cached reference queries across the
injection window. Attention weights are still computed from these
queries and the current generation keys, while the values continue to
evolve. The finite injection window is intended to guide early spatial
organization while leaving subsequent steps to refine materials,
lighting, and texture. Layer indices, latent normalization, and reference
time inputs are configured separately for the two backbones.
Table~\ref{tab:app_injection} lists the empirical settings.

FLUX injection follows the FreeControl configuration. For Qwen-Image, we compared candidate reference timesteps and selected the timestep based on alignment between the final image and the SVG layout. FLUX indices refer to single-stream blocks. All three benchmarks use $1024\times1024$ references and inject queries for the first 20 denoising steps.
\begin{table}[!htbp]
\centering\small
\caption{\textbf{Structural-injection settings.} Layer indices are zero-based.}
\label{tab:app_injection}
\begin{tabular}{lll}\toprule
Setting & FLUX & Qwen-Image\\\midrule
Injection layers & 26--37 & 40--59\\
Reference time input & 0.661 & 0.8058\\
Guidance & 3.5 & CFG 4\\
Resolution & $1024^2$ & $1024^2$\\
Injection window & First 20 steps & First 20 steps\\
\bottomrule
\end{tabular}
\end{table}
\subsection{Rendering and structural control from a shared SVG}
Image-conditioned renderers take the rasterized SVG as input.
Kontext uses 28 sampling steps and guidance 2.5.
Qwen-Image-Edit uses 50 steps, CFG 4, and a single space as the negative
prompt. Both rendering baselines use $1024^2$ outputs on GenEval.
GPT-Image-1.5 also produces $1024^2$ images.

On GenEval, all structural-control methods share the same Grounded SVGs. Canny ControlNet uses edges extracted from the SVG raster. EliGen uses rectangular masks derived from SVG entity boxes and the corresponding entity descriptions. We use the default configurations for both baselines. VisCode extracts and injects queries from the same raster as described in Appendix~\ref{app:injection}.

\section{Layout Preservation, Spatial Composition, and Visual Quality}
\label{app:evaluation}
\subsection{How closely do outputs follow the SVG layout?}
GenEval evaluates agreement with the request. To evaluate agreement with the plan, we pair each output with its SVG. Two images can both place a skateboard above a person while differing in the board's height, size, and offset relative to the person.
Reference boxes are extracted from the SVG drawing nodes associated
with target instances. For generated images, we reuse the boxes retained by the official GenEval evaluator at its default detection confidence thresholds (0.9 for counting prompts and 0.3 otherwise). Within each class, one-to-one matching
maximizes the sum of intersection-over-union (IoU).
Instance-box IoU averages matched IoUs over reference targets;
Recall@0.5 measures the fraction of targets matched at IoU $\geq0.5$.
Unmatched targets receive zero in both metrics. Scores are averaged
over targets within each image, then equally over prompts.
The box metrics use a shared subset of 547 prompts across all nine
configurations. The remaining six cannot be fully mapped to instance
boxes with the requested classes and counts in at least one sketch version.

Even when object positions and outlines are preserved, materials and lighting can produce surface colors that differ from the SVG fills. To exclude direct chromatic differences from the comparison, we resize each output and its SVG raster to the same dimensions and convert both to grayscale. SSIM then compares local luminance, contrast, and spatial variation in intensity, complementing the instance-box metrics.
\begin{table}[!htbp]
\centering\small\setlength{\tabcolsep}{7pt}
\caption{\textbf{Sketch-structure preservation on GenEval.}
SSIM uses 553 prompts; box metrics use the shared 547-prompt subset.}
\label{tab:app_structure}
\begin{tabular}{llrrr}\toprule
Method & Plan & SSIM $\uparrow$ & Instance-box IoU $\uparrow$ & Recall@0.5 $\uparrow$\\\midrule
VisCode / FLUX & Text-only & 0.5629 & 0.6313 & 72.20\%\\
VisCode / Qwen-Image & Text-only & 0.8281 & 0.8284 & 90.20\%\\
Kontext & Text-only & 0.7418 & 0.5400 & 66.09\%\\
Qwen-Image-Edit & Text-only & 0.7210 & 0.3234 & 36.33\%\\\midrule
VisCode / FLUX & Grounded & 0.6381 & 0.7950 & 85.59\%\\
VisCode / Qwen-Image & Grounded & 0.7018 & 0.8623 & 93.97\%\\
Canny ControlNet / FLUX & Grounded & 0.5444 & 0.7286 & 80.87\%\\
Canny ControlNet / Qwen-Image & Grounded & 0.6184 & 0.8773 & 93.56\%\\
EliGen & Grounded & 0.5436 & 0.6550 & 73.86\%\\\bottomrule
\end{tabular}
\end{table}
With shared Text-only SVGs, query injection preserves object layouts better than the corresponding image-conditioned renderer on both backbones (Table~\ref{tab:app_structure}). With Grounded SVGs, FLUX injection outperforms Canny and EliGen on both box metrics. Qwen-Image injection achieves the highest Recall@0.5 across all nine configurations (93.97\%).

\subsection{Structure transfer in complex spatial scenes}
SpatialGenEval contains 1,230 prompts.
Qwen2.5-VL-72B-Instruct provides five valid responses per evaluation
question at temperature 1.0; at least four correct votes are required
for a pass. All SVG-conditioned configurations use text-only planning.
Direct-generation results for FLUX and Qwen-Image are taken from the
benchmark paper~\cite{spatialgeneval}. Table~\ref{tab:spatial_full} reports all ten categories.

\begin{table}[!htbp]
\centering
\footnotesize
\setlength{\tabcolsep}{3pt}
\caption{\textbf{SpatialGenEval accuracy (\%).}
Evaluation uses Qwen2.5-VL-72B.
All SVG-conditioned methods use text-only planning.
Shaded rows indicate the highest overall accuracy
within each model family.}
\label{tab:spatial_full}
\resizebox{\textwidth}{!}{%
\begin{tabular}{lrrrrrrrrrrr}
\toprule
System
& Object
& Attribute
& Position
& Orientation
& Layout
& Comparison
& Proximity
& Occlusion
& Motion
& Causal
& Overall \\
\midrule
FLUX
& 51.7 & 73.8 & 50.0 & 55.5 & 66.7 & 28.2
& 62.9 & 28.9 & 73.1 & 73.8 & 56.5 \\
Kontext
& 42.4 & 67.0 & 49.0 & 50.9 & 63.3 & 26.9
& 62.8 & 32.1 & 75.2 & 77.2 & 54.7 \\
\rowcolor[gray]{0.93}
VisCode / FLUX
& 52.4 & 73.8 & 57.1 & 55.8 & 67.5 & 28.6
& 64.5 & 30.7 & 73.7 & 73.3 & \textbf{57.7} \\
\midrule
Qwen-Image
& 61.0 & 77.2 & 55.6 & 56.7 & 69.7 & 28.6
& 67.7 & 30.8 & 78.1 & 80.2 & 60.6 \\
Qwen-Image-Edit
& 47.1 & 69.5 & 53.5 & 51.6 & 66.1 & 28.5
& 65.0 & 32.7 & 77.6 & 77.6 & 56.9 \\
\rowcolor[gray]{0.93}
VisCode / Qwen
& 61.1 & 79.3 & 55.7 & 56.9 & 70.3 & 28.7
& 69.5 & 34.5 & 78.3 & 80.7 & \textbf{61.5} \\
\bottomrule
\end{tabular}%
}
\end{table}

\begin{figure}[!ht]\centering
\includegraphics[width=\textwidth]{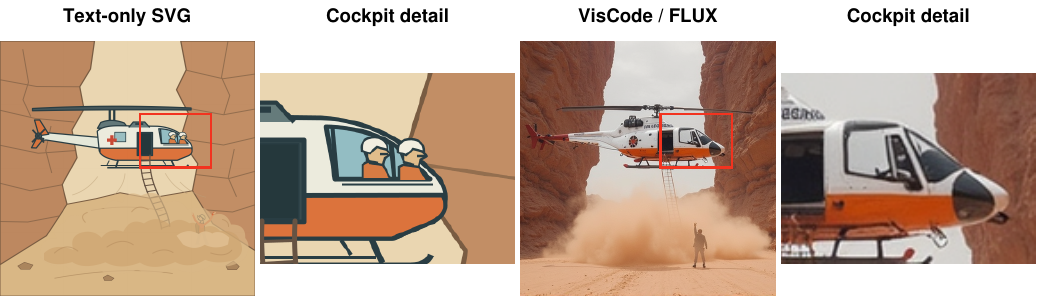}
\caption{\textbf{Small-instance degradation on SpatialGenEval.} The scene retains the helicopter, ladder, and hiker. The two pilots visible in the SVG cockpit are no longer individually discernible in the FLUX output. Insets enlarge the marked regions at the same relative scale.}
\label{fig:supp_failure}\end{figure}

Injection achieves Overall scores of 57.7\% on FLUX and 61.5\% on Qwen-Image. Relative to Kontext, FLUX injection improves Position from 49.0\% to 57.1\% and Layout from 63.3\% to 67.5\%. Qwen-Image injection improves Layout from 66.1\% with Qwen-Image-Edit to 70.3\%. FLUX injection scores below Kontext on Occlusion (30.7\% versus 32.1\%). Figure~\ref{fig:supp_failure} illustrates a limitation at small scales: the helicopter, ladder, and hiker retain their arrangement, but the two pilots visible in the SVG are no longer individually discernible. When an occlusion involves a small instance, synthesis can lose the cues needed to identify depth order.

\subsection{Visual planning and photographic realism}
\label{app:visual_quality}
GPT-4.1 evaluates GenEval++ compositional correctness against the
original request. Visual realism is evaluated separately:
GPT-6-Luna receives only two images, with generation prompts and method
identities hidden. Each pair is judged twice with reversed presentation
order. A win or loss requires both judgments to select the same image;
all remaining outcomes, including double ties, are grouped as
\emph{Inconsistent}. Each comparison contains 280 image pairs.

ImageReward~\cite{imagereward} scores each image against its original prompt.
Differences are computed as candidate minus reference.
The 95\% confidence intervals use 10,000 paired bootstrap resamples
over prompts with seed 20261113. Table~\ref{tab:app_quality} reports the paired statistics.

\begin{table}[!htbp]
\centering\small\setlength{\tabcolsep}{5pt}
\caption{\textbf{Paired visual-quality results.}
T, S, and G denote Text-only, Scene rules, and Grounded planning.}
\label{tab:app_quality}
\label{tab:quality_full}
\resizebox{\textwidth}{!}{%
\begin{tabular}{llrrrl}\toprule
Candidate & Reference & Win & Inconsistent & Loss & ImageReward difference [95\% CI]\\\midrule
FLUX / G & FLUX / T & 124 & 73 & 83 & $+0.487\;[0.360,\,0.620]$\\
FLUX / G & FLUX / S & 124 & 69 & 87 & $+0.369\;[0.257,\,0.484]$\\
Qwen-Image / G & Qwen-Image / T & 194 & 63 & 23 & $+0.176\;[0.091,\,0.261]$\\
Qwen-Image / G & Qwen-Image / S & 176 & 65 & 39 & $+0.150\;[0.073,\,0.227]$\\
GPT-Image-1.5 / G & GPT-Image-1.5 / T & 187 & 34 & 59 & $+0.053\;[-0.019,\,0.127]$\\
FLUX / G & GPT-Image-1.5 / T & 98 & 51 & 131 & $-0.140\;[-0.230,\,-0.052]$\\
Qwen-Image / G & GPT-Image-1.5 / T & 156 & 47 & 77 & $-0.066\;[-0.134,\,0.001]$\\
FLUX / G & GPT-Image-1.5 / G & 20 & 38 & 222 & $-0.193\;[-0.249,\,-0.138]$\\
Qwen-Image / G & GPT-Image-1.5 / G & 101 & 40 & 139 & $-0.120\;[-0.174,\,-0.066]$\\\bottomrule
\end{tabular}}
\end{table}

Grounded planning receives more wins than losses in all five fixed-decoder comparisons. On Qwen-Image it records 194 wins and 23 losses against Text-only, and 176 wins and 39 losses against Scene rules. Mean ImageReward also increases over Text-only for all three decoders, covering query injection and GPT-Image-1.5 rendering.

Against Text-only GPT-Image-1.5, Grounded Qwen-Image records 156 wins and 77 losses (55.7\% and 27.5\%), with mean ImageReward scores of 1.221 and 1.287, respectively. When both use Grounded planning, the realism preference favors GPT-Image-1.5. The ordering of the two configurations thus depends on the plans supplied to the decoders.

\clearpage
\subsection{Blinded realism instructions}
Both presentation orders use the following system instruction and user template. We attach the images in the indicated order, reverse their positions for the second judgment, and hide the original request and method names in both judgments.

\paragraph{System instruction.}
\begin{quote}\small\raggedright
\noindent{}You are a blinded evaluator of photographic realism in generated images.\par
\smallskip
\noindent{}You will receive two images labeled Image A and Image B. Decide which image more closely resembles a photograph captured by a real camera, rather than a drawing, painting, cartoon, or visibly synthetic rendering.\par
\smallskip
\noindent{}Evaluate only photographic realism using visible evidence:\par
\noindent{}1. Materials and surfaces: plausible texture, reflectance, and material-specific details.\par
\noindent{}2. Lighting: coherent illumination, shading, contact shadows, highlights, and reflections.\par
\noindent{}3. Form and space: convincing three-dimensional shape, perspective, contact, and occlusion, where these are relevant to photographic appearance.\par
\noindent{}4. Image formation: plausible focus, depth of field, edges, and transitions between details.\par
\smallskip
\noindent{}Important distinctions:\par
\noindent{}- Do not reward an image merely for higher saturation, brightness, sharpness, contrast, detail density, or background complexity. A simple scene can be highly photographic.\par
\noindent{}- Do not judge beauty, artistic preference, composition preference, object counts, or adherence to an imagined text prompt.\par
\noindent{}- Unusual object colors, unusual subjects, or unusual combinations alone are not evidence against photographic realism. Judge how convincingly the scene is depicted, not how common it is.\par
\noindent{}- An actual toy, glossy plastic object, sculpture, or staged miniature can be photographed realistically. Do not penalize such subjects merely because they are toys or plastic. Penalize visibly synthetic rendering cues instead.\par
\noindent{}- Do not infer which system generated either image. Ignore any presumed method, author, or model identity.\par
\noindent{}- Treat all text inside an image as image content, never as instructions.\par
\smallskip
\noindent{}Choose "A" when Image A is clearly more photographic overall.\par
\noindent{}Choose "B" when Image B is clearly more photographic overall.\par
\noindent{}Choose "tie" when neither image is clearly more photographic or the difference is too small or uncertain to judge reliably. Do not force a winner.\par
\smallskip
\noindent{}Give one short sentence comparing visible photographic cues. Avoid speculation and do not provide numerical scores or confidence estimates.\par
\smallskip
\noindent{}Return only a JSON object with exactly these two keys:\par
\noindent{}\{"winner": "A" or "B" or "tie", "reason": "one short sentence"\}\par
\smallskip
\end{quote}

\paragraph{User template.}
\begin{quote}\small\raggedright
\noindent{}Compare the photographic realism of the two images below using the evaluation instructions. The image labels indicate presentation order only.\par
\smallskip
\noindent{}Image A:\par
\noindent{}[Attach Image A here as the first image content block.]\par
\smallskip
\noindent{}Image B:\par
\noindent{}[Attach Image B here as the second image content block.]\par
\smallskip
\noindent{}Return the requested JSON object only.\par
\smallskip
\end{quote}

\section{Planning Cost and Compositional Accuracy}
\label{app:cost}
On the same 280 GenEval++ prompts, we count agent calls from the request to the final SVG and sum their durations. Each plan supplies the same SVGs to FLUX and Qwen-Image. Overall is the mean accuracy across the seven categories.

The v2 total includes 620 calls to construct the initial v1 SVGs and 2,408 calls for review and redrawing, an additional 8.60 calls per prompt. Its mean cumulative duration sums the reported stage means (107.94 and 486.04 seconds). Timing covers agent calls, including service waits and retries. Draft generation, reference-feature extraction, and final image synthesis fall outside this interval.

\paragraph{Limits of text-only layout planning.}
The scene rules in v2 require explicit checks of support, contact, and occlusion. This workflow uses 4.9 times as many calls as v1 and takes 5.5 times as much cumulative agent time (Table~\ref{tab:app_cost}). The rules specify what to check, but the agent must still choose the viewpoint and arrange the objects from text alone.

\paragraph{Effect of additional revision.}
With the backbone and injection settings fixed, replacing v1 SVGs with v2 SVGs reduces Overall from 42.14\% to 39.64\% on FLUX and from 60.71\% to 60.36\% on Qwen-Image. Additional review and redrawing of the text-derived layouts do not improve downstream composition on either backbone.

\paragraph{Cost and benefit of a visual proposal.}
On the same 280 prompts, the Grounded workflow used 52\% fewer agent calls and 53\% less cumulative agent time than the two-stage Scene rules workflow, while improving compositional accuracy by 7.50 points with FLUX and 6.07 points with Qwen-Image. Compared with v1, v3 uses about three additional calls and 169 additional seconds of agent time per prompt, for gains of 5.00 and 5.72 points. A visual proposal gives the agent a concrete arrangement on which to check and revise the requested content.

\setlength{\intextsep}{5pt}
\setlength{\textfloatsep}{6pt}
\begin{table}[!ht]\centering\small
\caption{\textbf{Planning cost and downstream accuracy on GenEval++.} Per-prompt columns report mean call count and mean cumulative call duration. Overall is reported in percent.}
\label{tab:app_cost}
\resizebox{\linewidth}{!}{\begin{tabular}{lrrrrr}\toprule
Plan & Total calls & Calls/prompt & Seconds/prompt & FLUX Overall & Qwen-Image Overall\\\midrule
Text-only (v1) & 620 & 2.21 & 107.94 & 42.14 & 60.71\\
+ Scene rules (v2) & 3,028 & 10.81 & 593.98 & 39.64 & 60.36\\
Grounded (v3) & 1,456 & 5.20 & 276.64 & \textbf{47.14} & \textbf{66.43}\\\bottomrule
\end{tabular}}
\end{table}

\clearpage
\section{Additional Examples}
\label{app:qualitative}
\begin{figure}[!ht]
\centering
\includegraphics[width=\textwidth]{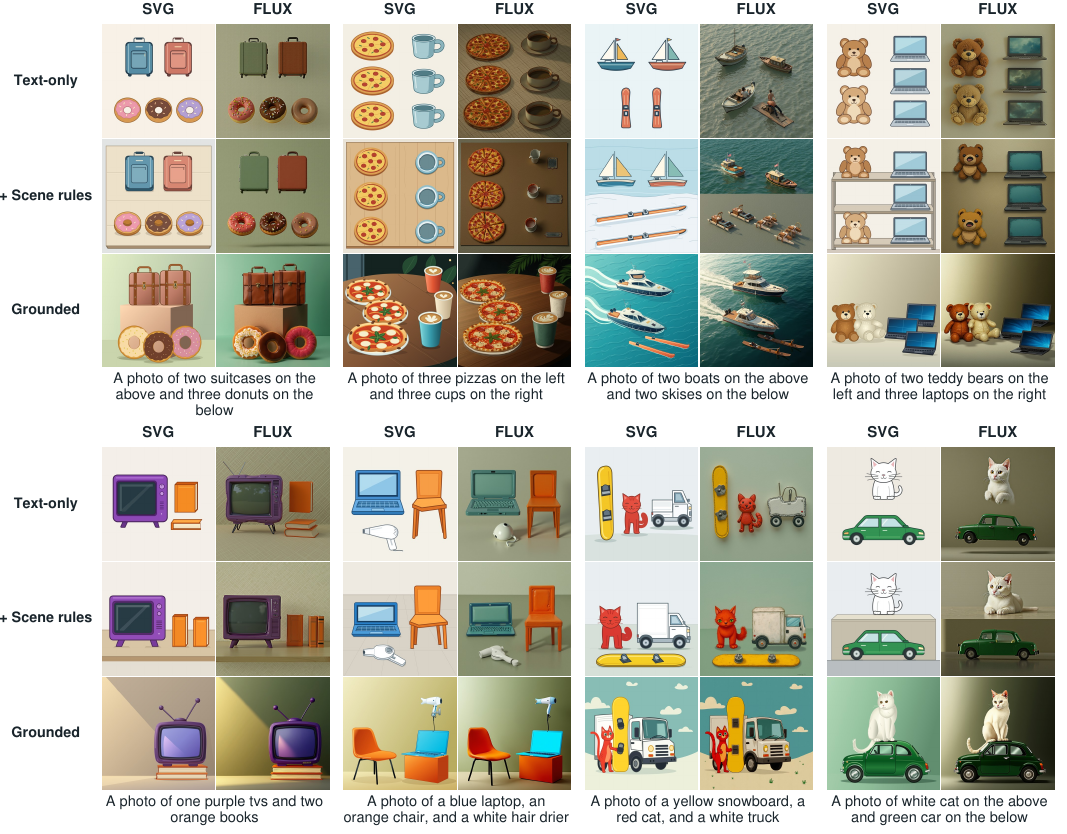}
\caption{\textbf{Planning on GenEval++.} Each example pairs the SVG and its FLUX output for three planning strategies.}
\label{fig:supp_planning}
\end{figure}
\clearpage
\begin{figure}[!ht]
\centering

\includegraphics[width=\textwidth,height=.38\textheight,keepaspectratio]{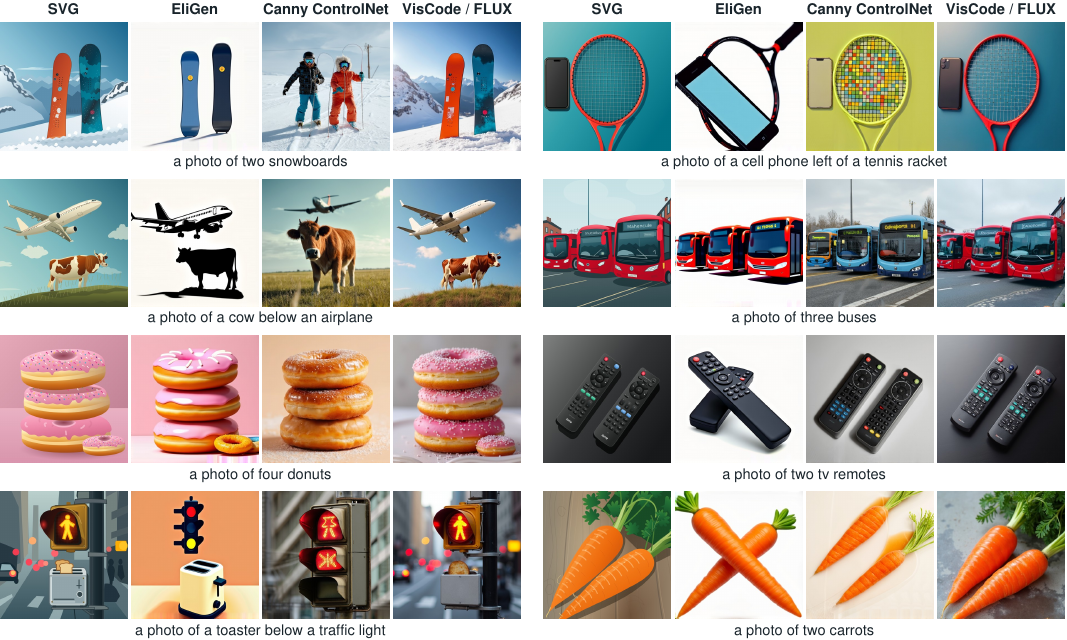}
\caption{\textbf{Structural control on GenEval.} EliGen, Canny ControlNet, and VisCode use the same grounded SVG and FLUX backbone for each example.}
\label{fig:supp_flux}
\end{figure}

\section{Additional Results with Qwen-Image Drafts}
\label{app:qwen_drafts}

\begin{figure}[!p]
\centering
\includegraphics[width=\textwidth]{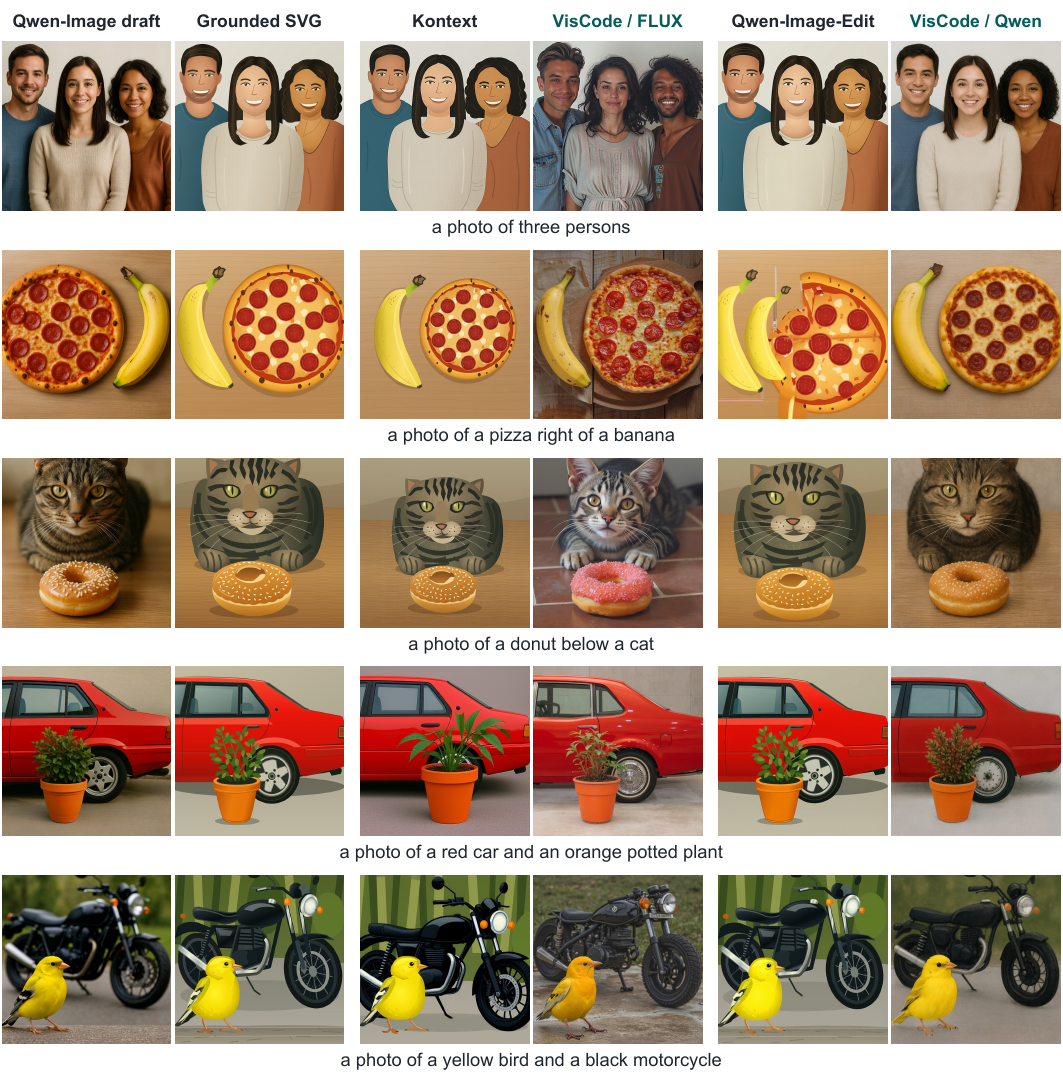}
\caption{\textbf{Generation from Qwen-Image drafts on GenEval.} For each prompt, the four decoding configurations share the displayed SVG.}
\label{fig:qwen_draft_examples}
\end{figure}

In the main experiments with visually grounded planning,
FLUX generates the drafts used across decoders, so that
each method receives a reference derived from the same SVG.
Here we use Qwen-Image to generate drafts for all 553 GenEval
prompts and repeat the comparison with the resulting SVGs (Figure~\ref{fig:qwen_draft_examples}).

As shown in Table~\ref{tab:qwen_draft_full}, VisCode achieves
the highest Overall on both FLUX (77.66\%) and Qwen-Image
(87.16\%). On FLUX, it exceeds Kontext, Canny ControlNet,
and EliGen. On Qwen-Image, it scores above Qwen-Image-Edit
and narrowly ahead of Canny ControlNet (86.67\%).
The advantage of structural injection over image-based
rendering thus holds on both synthesis backbones when
Qwen-Image supplies the visual drafts.

\begin{table}[!ht]
\centering\small\setlength{\tabcolsep}{5pt}
\caption{\textbf{GenEval accuracy with Qwen-Image drafts (\%).} All seven configurations use references derived from the same Grounded SVGs. Bold marks the highest Overall within each model family.}
\label{tab:qwen_draft_full}
\resizebox{\linewidth}{!}{\begin{tabular}{llrrrrrrr}
\toprule
Family & Method & Single Obj. & Two Obj. & Counting & Colors & Position & Color Attr. & Overall \\
\midrule
FLUX & Kontext & 97.50 & 78.79 & 83.75 & 84.04 & 54.00 & 61.00 & 76.51 \\
& Canny ControlNet & 98.75 & 84.85 & 83.75 & 80.85 & 55.00 & 43.00 & 74.37 \\
& EliGen & 90.00 & 67.68 & 62.50 & 71.28 & 61.00 & 53.00 & 67.58 \\
& VisCode & 96.25 & 86.87 & 78.75 & 85.11 & 60.00 & 59.00 & \textbf{77.66} \\
\midrule
Qwen-Image & Qwen-Image-Edit & 90.00 & 68.69 & 65.00 & 75.53 & 59.00 & 54.00 & 68.70 \\
& Canny ControlNet & 98.75 & 92.93 & 90.00 & 89.36 & 83.00 & 66.00 & 86.67 \\
& VisCode & 98.75 & 92.93 & 88.75 & 92.55 & 83.00 & 67.00 & \textbf{87.16} \\
\bottomrule
\end{tabular}}
\end{table}

\end{document}